\documentclass[11pt,a4paper]{article}
\usepackage[a4paper,margin=25mm,headheight=14pt]{geometry}
\usepackage[T1]{fontenc}
\usepackage{lmodern}
\usepackage{microtype}
\usepackage{graphicx}
\usepackage{float}
\usepackage{xcolor}
\usepackage{booktabs,tabularx,longtable,array,multirow}
\usepackage{tikz}
\usetikzlibrary{arrows.meta,positioning,shapes.geometric,fit,calc}
\usepackage{enumitem}
\usepackage{fancyhdr}
\usepackage{hyperref}
\usepackage{caption}
\usepackage{titlesec}
\definecolor{ink}{HTML}{111111}
\definecolor{teal}{HTML}{3F4A46}
\definecolor{pale}{HTML}{F7F8F7}
\definecolor{muted}{HTML}{555555}
\hypersetup{colorlinks=true,linkcolor=black,citecolor=black,urlcolor=black,
  pdftitle={DECIDE: Decision Evaluation in Calls: Intent, Dialogue and Emotion},
  pdfauthor={Harsh Pare, Naman Jain, Jayakrishna Sahit Patnala, Sachin Kumar Singh, Siddharth Batra}}
\titleformat{\section}{\large\bfseries\color{ink}}{\thesection}{0.7em}{}
\titleformat{\subsection}{\normalsize\bfseries\color{teal}}{\thesubsection}{0.7em}{}
\setlist{nosep,leftmargin=1.5em}
\renewcommand{\arraystretch}{1.18}
\newcolumntype{Y}{>{\raggedright\arraybackslash}X}

\begin{document}

\begin{center}
\includegraphics[height=0.40in]{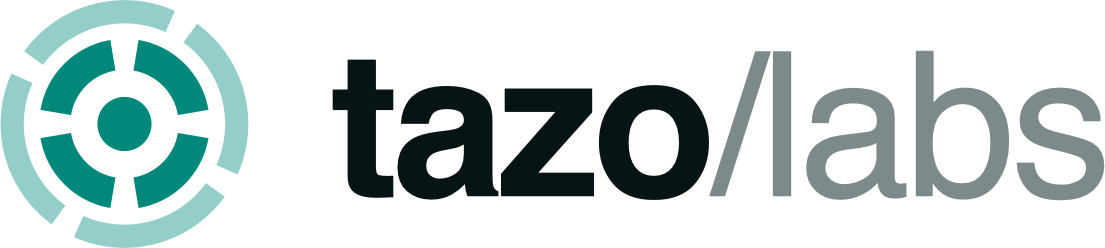}\hspace{0.55in}\includegraphics[height=0.40in]{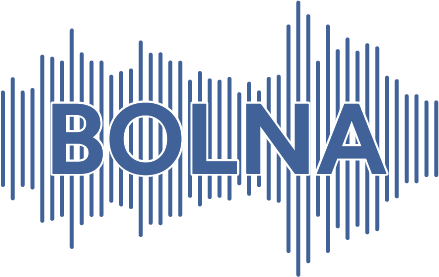}\par
\vspace{0.5em}
{\LARGE\bfseries\color{ink} DECIDE: Decision Evaluation in Calls: Intent, Dialogue and Emotion\par}
\vspace{1em}
{\small Harsh Pare$^{1}$, Naman Jain$^{1}$, Jayakrishna Sahit Patnala$^{1}$\\ Sachin Kumar Singh$^{1}$, Siddharth Batra$^{2}$\par}
\vspace{0.35em}
{\small $^{1}$Tazo Labs \qquad $^{2}$Bolna\par}
\vspace{0.8em}
\begin{tabularx}{0.96\linewidth}{>{\bfseries}rY}
Homepage: & \url{https://benchmark.tazolabs.com}\\
Code: & \url{https://github.com/tazolabs/DECIDE}\\
Samples: & \url{https://huggingface.co/datasets/tazolabs/DECIDE-samples}
\end{tabularx}
\end{center}
\vspace{0.6em}
\section*{Abstract}
Voice AI call systems are rapidly transforming from scripted interactive voice response menus to smarter systems that can hold human-like conversations. They are getting widely adopted in customer-facing settings like banking, finance and healthcare.  A majority of voice AI systems work on a cascaded architecture, where an automatic speech recognition (ASR) model transcribes the speech to text, and the downstream decisions are made using the transcribed text. The agent never makes use of the audio signals directly, thereby losing out on prosodic and other acoustic cues. The current LALMs can process these audio signals, but are way too expensive in terms of both cost and latency, which are of utmost importance in a voice AI setting. Audio decision models offer a more efficient and cheaper way to integrate acoustic signals directly in a voice AI system. We introduce DECIDE, a benchmark for evaluating audio decision models on grounded tasks with real-world complexity. We used 570 production AI-human call recordings to create 4867 questions covering tasks like business intent, intent routing, tool selection, turn taking and voice properties. These questions are based on clips of duration ranging from 3 seconds to 25 seconds, extracted from these AI-human call recordings.  

We evaluated 25 models on DECIDE, across two categories, models which directly take audio as input and models which take the transcribed text as input (STT + text). We take into account the accuracy, average latency and cost incurred on the full benchmark run. To combine the observations across these three metrics, we introduce DECIDE Balance Score (DBS). Tazo Large ranks first according to DBS (71.70), with 74.34\% accuracy, 474ms average latency and full-run cost of \$3.12. Gemini 2.5 Flash has the highest accuracy (77.83\%) but a lower DBS (39.34), reflecting its much higher latency and cost. As expected, the models which take text as input perform poorly on voice-based properties, with an average accuracy of just 2.1\% across 6 models, compared to an average accuracy of 69.8\% across 19 models for audio models.

The dataset used in the benchmark remains private, a public sample and hosted evaluation are available.

\section{Introduction}
Voice agents have seen the majority adoption in settings where the exchanges are bounded or are somewhat scripted in nature, for example an outbound call reminding the user to pay their pending dues, or qualifying a lead. Voice agents need to get smarter and more reliable to unlock the next level of use cases, which require an agent to interpret incomplete answers, keep track of the state of the conversation and choose appropriate next actions. These decisions may depend on more than just the recognized words: a caller's tone and emotions, overlapping speech, or an unfinished utterance can play a big role in identifying what the agent needs to do next.

The two broad system designs of voice agents have their own trade-offs. A cascaded system separates out the various tasks and provides more control points and better visibility to the developers, and also creates an audit trail for systems deployed in production. However, the conversation does not sound very natural as the reasoning layer never receives the acoustic details that are lost during transcription. Full-duplex audio systems-that listen and speak simultaneously-are still in the research phase and have not been adopted in production. They provide for fluent conversations, but do not guarantee correct completion of delegated professional workflows. Their integrated behavior can make it harder to inspect how a particular decision was reached. \cite{moshi}

Audio contains evidence that might influence the decision that needs to be made. Prosody can distinguish neutral acknowledgment from sarcasm or frustration, overlap and speaker changes can play a role in deciding turns, and timing can indicate whether a caller has completed their utterance. A text transcript can preserve lexical content but it missed out on the acoustic cues. Therefore, there is an inherent need for decision models that use the audio directly to make decisions, rather than just relying on the transcribed text.

TypeSafe AI's Jev, described as a System One model, introduced the concept of decision models. Given a question and a set of options, Jev returns calibrated probabilities over those options, and chooses the most probable option as the answer. ~\cite{jev}. This approach is quite relevant to voice agents, as they need to repeatedly make decisions from a finite set of possible options. These are decisions such as profiling the caller (age group, gender, language, accent), selecting a tool, routing a call based on intent, or deciding whose turn is it to speak. Audio decision models extend this approach by making choices directly from speech, thereby utilizing the acoustic properties that are omitted during transcription. An audio decision model can also speculate actions while the caller is still speaking, potentially reducing the perceived delay observed by the caller. It hears the partial utterance, and calls a tool if the confidence score exceeds a certain threshold. 

The relevant decisions arise across the voice-agent stack: user profiling, interpreting emotion and other prosodic cues, selecting a route or tool, and evaluating how the agent performed on the call once the call is over (post call evaluations). Some of these are evaluated directly in DECIDE; others, such as backchannel detection and post-call assessment, are potential applications of audio decision systems.

In this paper, we introduce DECIDE, the first audio decision benchmark built from production voice-agent calls. It contains 4,867 questions, spanning 32 tasks classified into six broader families: business and conversation, graph routing, tool decisions, turn taking, voice properties, and language switching. The benchmark relies on data that was annotated by 4 human reviewers. We evaluate both audio-native models and text-based models using the transcribed text, and report the accuracy, average latency, and cost for a full benchmark run. The DECIDE Balance Score (DBS) combines these metrics, assigning equal weight to accuracy and latency and a relatively smaller weight to cost.

The public leaderboard has a list of 25 models and their accuracy numbers. On the leaderboard, Tazo Large ranks first according to DBS. The results on the benchmark page describe this benchmark and the current submissions. The full benchmark dataset remains private, with a public sample on Huggingface with redacted PII. A hosted evaluation pipeline is available where researchers can evaluate their models on the DECIDE benchmark.

\begin{figure}[H]
\centering
\includegraphics[page=1,width=\linewidth]{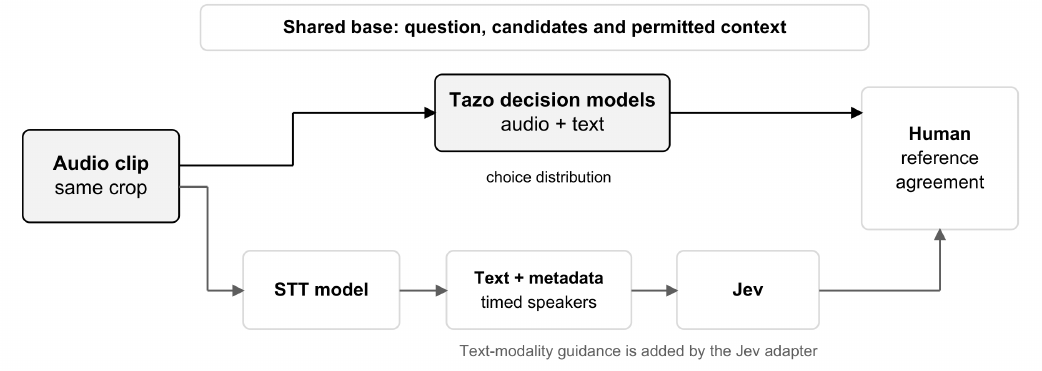}
\caption{Direct-audio and transcription-mediated decision pipelines. The systems share a base task specification, permitted context and candidate answers. The baseline additionally receives structured STT output and modality-specific guidance.}
\label{fig:pipeline}
\end{figure}

\section{Related work}
Audio LLMs have been prevalent for the last few years and have been used for a variety of use cases like speech understanding, conversational intelligence and audio generation. Meta GSLM~\cite{gslm}, Google AudioLM~\cite{audiolm}, Qwen-Audio~\cite{qwen} were some of the first few audio LLMs. Several audio and speech related benchmarks have since come up, which evaluate audio LLMs on tasks like spoken-language understanding, question-answering based on audio, music understanding.

The earlier benchmarks covered several parts of the speech and audio domain. SUPERB~\cite{superb} and HEAR~\cite{hear} evaluate learned speech and audio representations across sets of downstream tasks. SLUE~\cite{slue} and Dynamic-SUPERB~\cite{dynamic} focus on spoken-language understanding, and VoiceBench~\cite{voicebench} tests voice assistants built with language models. MMAU~\cite{mmau}, AudioBench~\cite{audiobench}, and AIR-Bench~\cite{airbench} evaluate models on some broad audio understanding and reasoning tasks. These benchmarks provide useful evaluations based on speech and sound, but their main focus is not the decisions that a voice agent needs to  make during a call. 

Speech and audio benchmarks test more than just recognition. MMSU has questions across 47 subtasks related to  spoken-language understanding, including phonetic, prosodic, semantic, and paralinguistic judgments~\cite{mmsu}. MMAR evaluates reasoning across speech, environmental audio and music~\cite{mmar}. VoxParadox focuses on paralinguistic understanding. It tests audio LLMs on tasks which specifically require the model to focus on the vocal delivery and acoustic qualities rather than the semantic content of the audio~\cite{voxparadox}.

EARS-bench and AudioDecisionBench are recently released benchmarks which are more closely related to the focus of the DECIDE benchmark. EARS-bench contains multiple-choice questions across 38 task families, which include tasks like conversation dynamics, and some questions use clips that end before an utterance is completed~\cite{earsbench}. AudioDecisionBench evaluates decisions over audio and text. It tests how the models make use of each modality and handle situations where the answer is missing from the provided option set, and respond to questions which can have multiple plausible answers~\cite{audiodecisionbench}.

DECIDE is the first audio decision benchmark built from production calls between AI agents and human callers. It makes use of multilingual calls distributed across various call scenarios like lead qualification, recruitment, referrals, and sales. The questions in DECIDE are based on a certain point in a real call and may depend on the conversation history up to that point, the state of the conversation graph, or the tools available to the voice agent. The benchmark covers 32 tasks, including caller intent, routing, tool decisions, turn taking, and voice properties. DECIDE's focus is the decision that the voice agent must take at that specific point in time within the call environment.

There is a body of research studying decision models that output probabilities over a given set of options. For text based input this was first introduced by TypeSafe's Jev~\cite{jev}. More recently systems for audio input have been introduced such as Tazo Large by Tazo Labs~\cite{tazo}, Liquid AI's D1 Omni~\cite{d1}, Hume's Audio Decisions API~\cite{hume}, Decagon's Decibel~\cite{decagon}, and PolyAI's Dialog-DCN-1 model family~\cite{polyai}. These models integrate text input with audio to formulate decisions. Models are available either as open-weight models or hosted APIs and target various tasks and evaluation sets.

\section{Task formulation}
\begin{figure}[H]
\centering
\includegraphics[page=2,width=\linewidth]{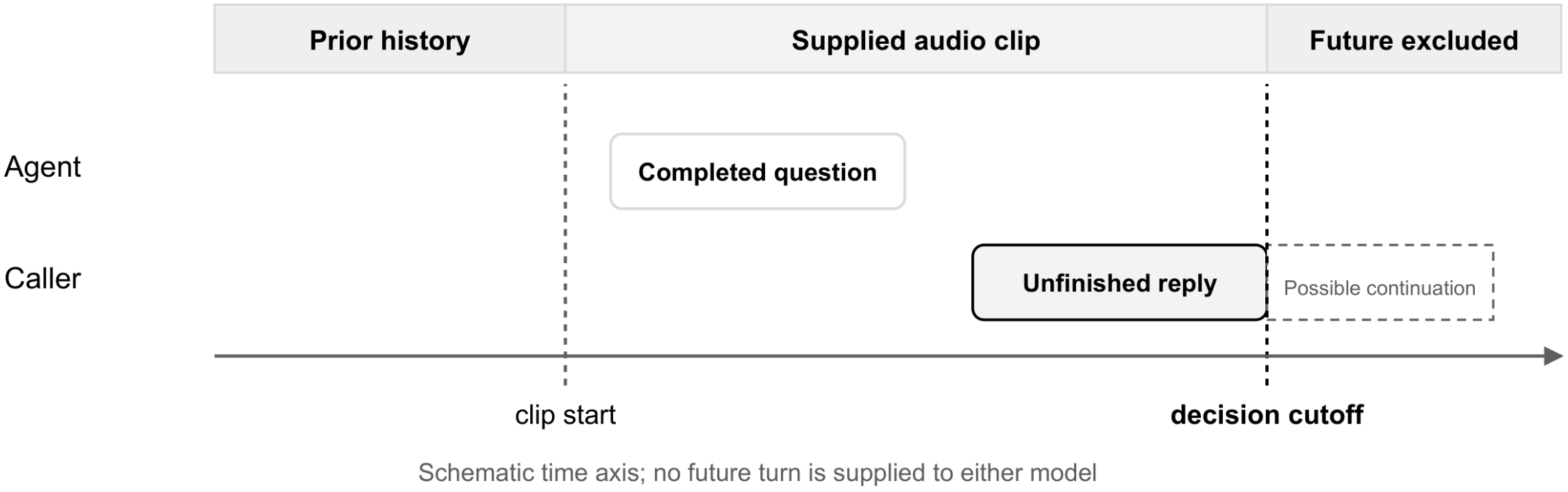}
\caption{Temporal boundary of evidence. In this example permitted history, evaluated clip and excluded future dialogue are separated. It is possible that the clip terminates prior to completion of the caller's turn. No real user speech or times have been used.}
\label{fig:boundary}
\end{figure}

Each instance in an evaluation consists of an audio clip, the preceding conversation, task relevant states (which include the active node in a graph if applicable), a question and options. Models must provide probabilities for the possible options. The correct option is provided as a human response. The decision cut off is the end of the audio clip. Thus models do not have access to any audio or conversation following this point. At the time of inference labels and other contextual information are not available. Audio only tasks require prediction of speaker count, emotion of caller, language switching and detection of disturbance in the audio. Previous context of the conversation cannot provide any additional information on what is present in the audio. Contextual tasks have access to the conversation context and state as well as the benchmark graph, for graph based tasks, as shown in Figure~\ref{fig:boundary}. Tasks are categorized into six families as shown in Table~\ref{tab:families}. Applicability is assessed on a per question basis. Appendix~\ref{app:rubrics} contains the full option vocabulary.

\begin{table}[t]
\centering\small
\begin{tabularx}{\linewidth}{p{.20\linewidth}p{.35\linewidth}Y}
\toprule
\textbf{Family}&\textbf{Representative decisions}&\textbf{Evidence and target}\\
\midrule
Business and conversation&Interest, availability, callback, profile, course, identity&Interpretation from the clip and the permissible history\\
Graph routing&Routing action; next graph node&Required action or location in graph at the point of cutoff\\
External tools&Selection; execution readiness&Appropriate external action\\
Turn taking&Agent; caller; end call; insufficient evidence&Whose turn it was/is to speak, not necessarily who actually speaks next\\
Voice properties&Caller emotion; disturbance; speaker count&The audible characteristics of the clip\\
Language behavior&Switch; no switch; insufficient evidence&Language change detected within the clip\\
\bottomrule
\end{tabularx}
\caption{The six families used to group the 32 benchmark tasks.}
\label{tab:families}
\end{table}

\section{Data and human annotation}
\subsection{Source and construction}
The audio dataset used to create this benchmark consists of multilingual recordings of real production calls between voice AI agents and human callers. These calls were collected over a period of 12 months leading up to the benchmark construction date. Some of the audio clips were rejected due to quality issues, or because they were in low resource Indic languages. The clips that are finally included in the benchmark are in English and Hindi, representing approximately 80\% and 20\% of the corpus respectively.

A state-of-the-art ASR model was used to transcribe the calls and produce timestamped segments. We used GPT-4.1 to create clips out of the longer audio files. These clips were created using the timestamped transcripts, so that we have different types of scenarios like multiple agent-human turns, single agent-human turn, only human turn. The call recordings comprised of different kinds of agents with different voices and accents, and various business scenarios like recruitment, lead qualification, sales calls, referral programs. We defined scenarios and preset questions in advance, based on each agent's business and intent fields, conversational graph, and audio tasks. Using the timestamped transcripts, GPT-4.1 proposed clip boundaries for these scenarios. Each clip had to fit within a specified duration bucket, and end at a point where the agent might need to make a decision. We created clips ranging from 3 seconds up to 25 seconds. Reviewers checked the proposed clips and questions, and discarded unsuitable examples. No LLMs were used to label the answers for these questions. 

Figure 3 summarizes this process.

\begin{figure}[H]
\centering
\includegraphics[page=3,width=\linewidth]{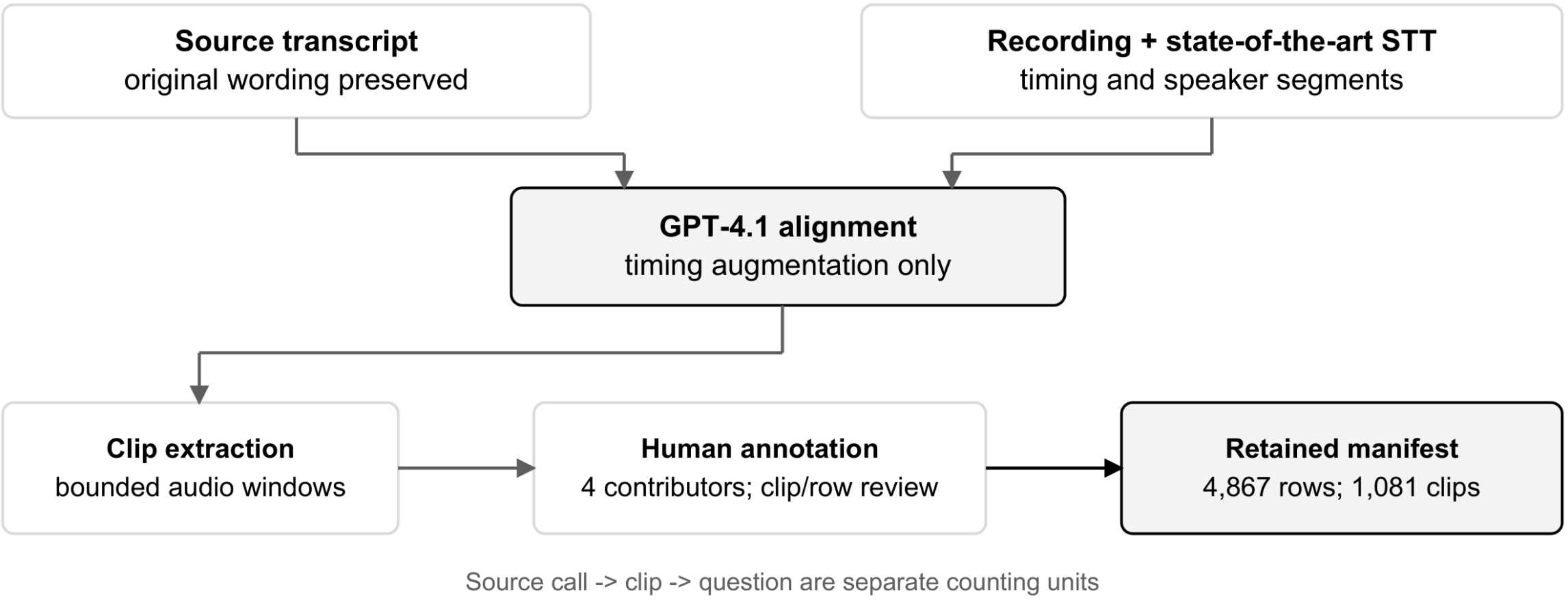}
\caption{Dataset preparation and annotation. Source wording and STT-derived timing are kept distinct. Clip-level retention and question-level inclusion are separate reviewer decisions.}
\label{fig:data}
\end{figure}

\begin{table}[t]
\centering\small
\begin{tabular}{lrr}\toprule
\textbf{Duration bucket}&\textbf{Unique clips}&\textbf{Decision rows}\\\midrule
3 to 5 seconds&114&552\\ 5 to 10 seconds&278&1,487\\ 10 to 15 seconds&272&1,269\\ 15 to 20 seconds&323&1,465\\ 20 to 25 seconds&94&94\\\midrule
\textbf{Total}&\textbf{1,081}&\textbf{4,867}\\\bottomrule
\end{tabular}
\caption{Benchmark composition. The clips come from 570 distinct source calls and 34 agents.}
\label{tab:duration}
\end{table}

\subsection{Agent specifications}
Calls from a single agent utilize the identical conversation graph and tool set. Utilizing both the production configurations and transcripts, we generated the graph and set of tools. Nodes of the graph represent stages of conversation and edges the acceptable transitions between them. The transition chosen is dependent on the customer's response. If the expected path is taken, the dialogue will advance to the next node. If the expected path is not taken, then other paths will be taken such as returning to the previous node to ask for missing information or to handle an interruption prior to resuming. The tools are actions used to change the state of an external resource such as sending data or saving a call back. Tool selection by the model does not mean that the action was performed. See Figure 4 for an example.

\begin{figure}[H]
\centering
\includegraphics[page=4,width=\linewidth]{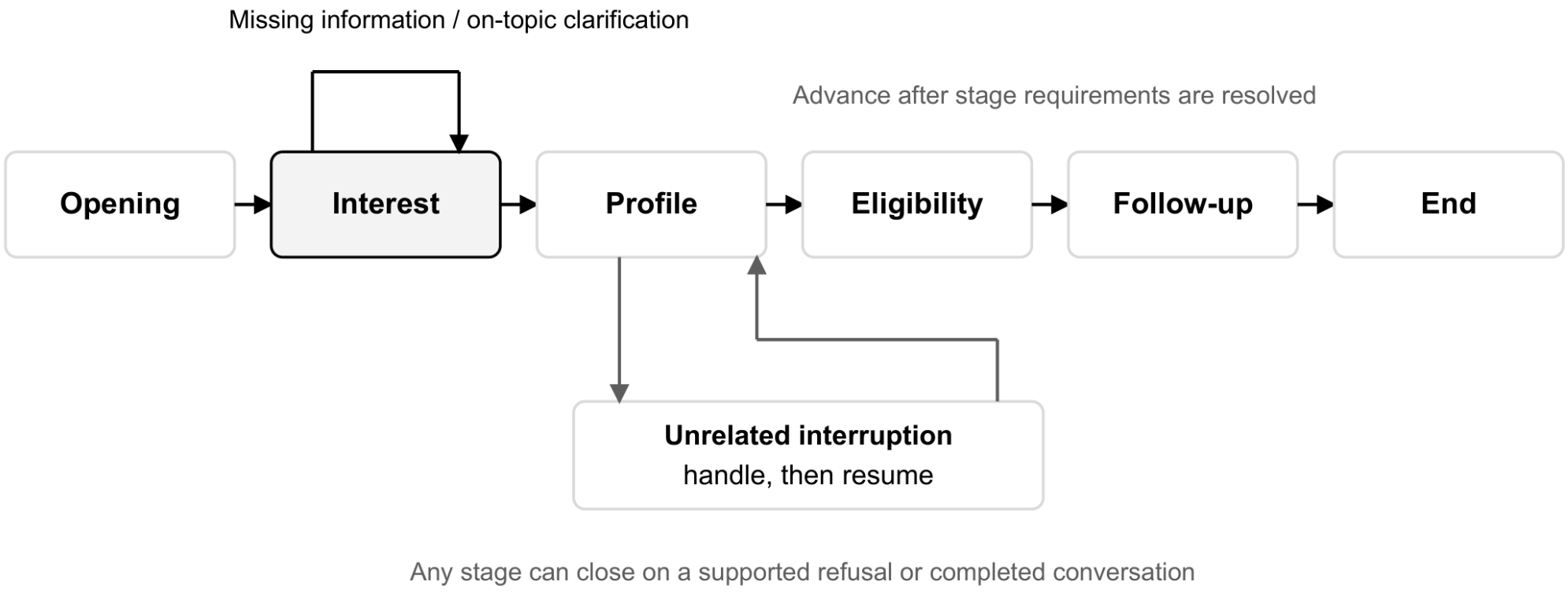}
\caption{Shows an example of a single agent conversation graph depicting a lead qualification process. Progression through the graph requires satisfying the criteria for each stage. Requests for clarification or further information within a stage allows the process to remain in that stage. Outside interruptions are handled and then the process returns to the point of interruption. A supported refusal, or finalization of the conversation, ends the process.}
\label{fig:graph}
\end{figure}

\subsection{Annotation and adjudication}
We designed an annotation tool to present audio clips to the annotators together with the corresponding questions and answer options. The tool also let the annotators see previous conversational turns allowed by the system, as well as the conversation graph and current state of the agent at the start of the clip. Four annotators, fluent in both Hindi and English, labeled each of the questions with no access to each other's labels.

Label agreement between any three of the four annotators was used to determine the final label. In cases where there was a tie, the annotators engaged in a discussion in an attempt to reach a consensus. About 70 questions were dropped as too ambiguous. Also 120 clips were removed by reviewers due to low audio quality, presence of speech impediments, or presence of any low resource language. The final benchmark consists of 1081 clips, 4867 questions, 570 calls, 34 agents and 32 tasks. Each question has one accepted primary answer; exact accuracy and accepted accuracy therefore coincide.

\section{Evaluation methodology}
\subsection{Systems and conditions}
We examine two types of input. First are direct-audio models, which take as input the audio, the question, the set of answer options, and any associated context. Second are text-based decision models, which do not support audio as an input. For these models, we first use a speech-to-text model to transcribe the audio, and supply this transcribed text, along with the question, answer options, and context to the text decision model. Neither model is given future turns of the conversation or the human reference answer.

\subsection{Scoring}
All models are evaluated on the identical set of questions from the DECIDE dataset using the identical reference labels. Accuracy is assessed across the 25 models shown on the public leaderboard. The leaderboard displays entries evaluated by the benchmark authors as well as user-submitted entries. The DECIDE version and questions remain identical to previous versions.

Accuracy, latency and cost to evaluate the benchmark are reported. Accuracy is calculated as the ratio of correct responses, in accordance with the reference answers provided, to the total number of questions, with no answer and invalid responses counting as incorrect. Latency is the average time to generate a prediction per question. The evaluation cost is given in US Dollars. Both average latency and cost of evaluation are documented in detail on the public leaderboard.

As a single value summarizing accuracy, latency and cost we introduce the DECIDE Balance Score (DBS). This metric weighs latency and accuracy more than cost:
\[
\mathrm{DBS}=100\times A^{0.40}\times\left[\frac{L_{\mathrm{ref}}}{L_{\mathrm{ref}}+L}\right]^{0.40}\times\left[\frac{C_{\mathrm{ref}}}{C_{\mathrm{ref}}+C}\right]^{0.20}
\]
where A is the model accuracy, L average latency in seconds, and C average cost in US Dollars. The value of reference latency and cost is 1.755 seconds and \$3.8628 respectively. Readers are provided with individual values of accuracy, latency and cost to compare trade-offs, alongside DBS.

\section{Results}
There are currently 25 models listed on the leaderboard; 19 fall under the ``Direct audio' category, and 6 fall under ``STT + text'. Averaging results for each model, accuracy for Direct audio is 64.4\%, whereas for STT + text it is 37.8\%.

Tazo Large ranks first by DBS with 71.70, accuracy of 74.34\%, latency of 474 ms, and cost of \$3.12 for the entire benchmark. Gemini Decision 1 ranks second by DBS with 70.27. Of all the models, Gemini 2.5 Flash has the highest accuracy of 77.83\%, but has latency of 5352 ms and a cost of \$11.28, resulting in a DBS of only 39.34. The highest performing STT + text model is STT + Jev, with an accuracy of 46.35\% and DBS of 59.96. These values are from the \href{https://benchmark.tazolabs.com/leaderboard}{current leaderboard}.

The mean accuracies for models on each input modality are provided in the table. Comparisons across categories are not possible for language switching as only one entry, Tazo Large, is reported.

\begin{table}[t]
\centering\small
\begin{tabularx}{\linewidth}{Y r r r}
\toprule
\textbf{Task family}&\textbf{Questions}&\textbf{Direct audio}&\textbf{STT + text}\\
\midrule
Voice-based properties&1,886&69.8\%&2.1\%\\
Business and conversations&1,403&63.5\%&63.2\%\\
Tool decisions&128&45.4\%&41.4\%\\
Graph routing&743&57.5\%&58.0\%\\
Turn taking&376&58.3\%&53.4\%\\
\bottomrule
\end{tabularx}
\caption{Mean accuracy by task family and leaderboard input category.}
\label{tab:user-family-means}
\end{table}

The greatest variance across input modalities occurs on voice related traits (emotion of caller, speaker count and noise). For these, Direct audio based models achieved on average 69.8\%, while STT + text models scored on average 2.1\%. Out of the 6 STT + text based models, 5 scored 0\% on this trait and STT + Jev achieved 12.6\%.

Averages on business and conversational related questions are 63.5\% for Direct audio based models and 63.2\% for STT + text based models, which shows that audio-native decision models can perform as well as text-based decision models on semantic tasks. Gemini 2.5 Pro achieved 78.5\% and STT + Perplexity Decider Flash achieved 73.8\% among text models. Averages for decisions on tools are 45.4\% and 41.4\% respectively, which strengthens the claim about semantic tasks even further. There was a nominal difference on the averages for graph routing, with STT + text being slightly higher. On turn taking, Direct audio scored on average 58.3\% while STT + text averaged 53.4\%. Qwen3.8 Omni Flash achieved the highest score of 82.7\% on turn taking.

\begin{table}[t]
\centering\small
\begin{tabularx}{\linewidth}{Y l r r r r}
\toprule
\textbf{Model}&\textbf{Leaderboard label}&\textbf{Accuracy}&\textbf{Cost (US\$)}&\textbf{Latency}&\textbf{DBS}\\\midrule
Tazo Large&Direct audio&74.34\%&3.12&474 ms&71.70\\
Gemini Decision 1&Direct audio&71.56\%&1.21&892 ms&70.27\\
Qwen2.5 Omni 7B&Direct audio&64.76\%&2.68&518 ms&68.21\\
Qwen2.5 Omni 3B&Direct audio&61.87\%&2.65&508 ms&67.15\\
STT + Jev&STT + text&46.35\%&1.68&685 ms&59.96\\
Gemini 2.5 Flash&Direct audio&77.83\%&11.28&5,352 ms&39.34\\\bottomrule
\end{tabularx}
\caption{Selected entries from the public DECIDE leaderboard, sorted by DBS. The final row has the highest accuracy in the snapshot.}
\label{tab:leaderboard}
\end{table}
\section{Discussion and conclusion}
Tazo Large occupies the first place on DBS with 74.34\% accuracy, 474 ms latency, and cost of \$3.12 for the whole benchmark. Gemini 2.5 Flash achieves accuracy of 77.83\%, which is higher than that of Tazo Large. Nevertheless, of the entries with full efficiency metrics, Tazo Large displays the lowest latency. Cost of Tazo Large's run is higher, but the combination of accuracy, latency and run cost result in the highest DBS among the entries.

When considering use of a model for voice agents, response time of the model is of great importance. This is because decisions have to be made before the call is over. Delays can lead to silent pauses during a call, or decisions can be arrived at after the window of opportunity to make a decision has closed. Cost is another factor that comes into play, as models can be expensive to run. The results show that the model with the highest accuracy score does not necessarily have the highest DBS. Tazo Large has top DBS score on account of lower latency of response.

The effectiveness of various task types also differs. For voice-based task types Direct audio models achieve, on average, 69.8\% while STT + text models achieve on average 2.1\%. For business and conversation task types the average is 63.5\% and 63.2\% respectively, and for graph routing task types 57.5\% and 58.0\% respectively. From these results, it can be concluded that some decisions require audio data to be processed while others do not. This cannot be stated for certain, as different models are used for comparison and the other modalities used for the models are not known.

DECIDE evaluates voice agent decisions in production. Currently, 25 models in total (Direct audio and STT + text) are compared on the public leaderboard. Besides DBS, they evaluate the models' accuracy and the time and cost to arrive at each decision. Currently, Tazo Large is the model with the highest DBS score, and has the lowest latency of the complete efficiency metrics. Overall, this demonstrates that evaluating models across both metrics of quality of decision, as well as cost and time required to execute such models, is effective.

\subsection*{Ethics, privacy, and availability}
The DECIDE dataset contains genuine production-level voice conversations between artificial intelligence (AI) agents and human callers. This data, and its usage, is bound by the contractual agreements of its respective deployments. Original recordings and transcriptions, as well as annotations, remain private. Diagrams presented herein contain synthetic representations of conversations, and no voice samples are included in this paper. Samples released to the public have been masked for personally identifiable information.

The hosted evaluation service allows models to be evaluated without exposing any aspect of the dataset. When a model endpoint is submitted, the service sends audio or text with the relevant context, and returns the aggregate score. The sample code for evaluation has been made available on GitHub, and the dataset sample can be accessed on Hugging Face.

\clearpage
\appendix
\section{Task rubrics and option vocabularies}
\label{app:rubrics}
Each task is accompanied by a rubric as well as a predefined set of options. Possible choices are based on critical decision points in the call, and can represent choices with high level of uncertainty, where evidence is inconclusive. Possible options for graph and tool based questions are constrained by the state of the agent's conversation graph as well as its available tools, respectively. For each question, the model is provided with the question as well as its possible options. The model is unaware of the correct response.

\footnotesize\setlength{\tabcolsep}{3pt}
\renewcommand{\arraystretch}{1.0}
\begin{longtable}{>{\raggedright\arraybackslash}p{.23\linewidth}>{\raggedright\arraybackslash}p{.67\linewidth}}
\caption{Task options used in the annotation schema.}\label{tab:rubrics}\\
\toprule\textbf{Task}&\textbf{Option vocabulary}\\\midrule\endfirsthead
\toprule\textbf{Task}&\textbf{Option vocabulary}\\\midrule\endhead
Caller emotion&Neutral or matter-of-fact; Satisfied or pleased; Enthusiastic or excited; Irritated or frustrated; Confused or puzzled; Disappointed or dissatisfied; Mixed or changing; Other emotion; Unclear; Caller not audible; Insufficient evidence.\\
Audio disturbance&None or minor; noticeable but intelligible; significant interference; uncertain\\
Speaker count&One; two; three or more; uncertain\\
Language switching&Switch detected; no switch detected; insufficient evidence\\
Next speaker&Agent; caller; end the call; insufficient evidence\\
Routing action&Stay or clarify; advance; handle interruption, then resume; wait; close\\
Next graph node&A node in the agent graph; insufficient evidence\\
Tool selection&An available tool; no tool; unsupported\\
Tool execution readiness&Ready; needs consent; needs arguments; blocked by a conflict; unsupported; no tool needed\\
Caller identity&Intended contact; proxy or relative; wrong person; unresolved identity\\
Availability for follow-up&Available now; busy or unavailable; asks to wait; unclear\\
Language preference&English; Hindi; Telugu; Tamil; Marathi; Kannada; Bengali; another language; no change requested; unclear\\
Callback request intent&Agent callback requested or accepted; caller will call back; callback declined; no callback requested; unclear\\
Interest in admission&Interested; not interested; conditional interest; undecided; unanswered\\
Program preference&Program named; multiple programs named; no preference; not answered; unclear\\
Academic profile shared&Qualification supplied; score supplied; both supplied; correction supplied; not answered; unclear\\
Exam status&Already attempted; score supplied; plans to attempt; has not attempted; declines a future exam; uncertain or undecided; unanswered\\
Admission status&Admitted elsewhere; already applied or registered; not admitted or applied; still exploring; future cycle; unclear\\
Material request&Requested; accepted; declined; no request; unanswered\\
Conversation repair&Repeat; clarify; wait; audibility problem; no repair needed; unclear\\
Address confirmation&Confirmed; rejected; corrected; new address supplied; unconfirmed\\
Information request&Fees or scholarship; Course or curriculum; Eligibility or exam; Campus or location; Hostel or study mode; Admission process or deadline; Placements; Other; No information request.\\
Response to agent question&Answers the question; acknowledgment only; contradicts or corrects; asks a question instead; requires clarification; unanswered\\
Cost concern&Unaffordable or over budget; asks for a fee breakdown; asks for scholarship or discount; price accepted; no cost concern; unclear\\
Admission interest and callback request (agent fields)&Yes; no; insufficient evidence\\
Exam or entrance plan (agent fields)&Yes; no; maybe; insufficient evidence\\
Lead qualification (agent field)&Qualified; not qualified; unsure; insufficient evidence\\
Stream of interest (agent field)&A listed program; insufficient evidence\\
Address change (agent field)&Yes; no; not provided; insufficient evidence\\
\bottomrule
\end{longtable}

\section{Annotation guide summary}
Annotators first listened to each audio clip before choosing a label. Annotators were restricted to evaluating audio within the audio clip and were unable to access other portions of the dialogue that occurred after the audio clip. Guidelines made a distinction between \textquoteleft requested information\textquoteright{} versus \textquoteleft provided information\textquoteright{}, \textquoteleft proposed action\textquoteright{} versus \textquoteleft executed action\textquoteright{} and \textquoteleft routing\textquoteright{} versus \textquoteleft decision outcome\textquoteright{}. Instructions also defined uncertainty labels as well as instructed annotators to record evidence and other notes.

\section{Public leaderboard snapshot}
\label{app:leaderboard}
The table depicts the public leaderboard as of December 2026. This benchmark, DECIDE v1.0, consists of 4,867 questions. The leaderboard updates on a rolling basis, so the numbers in this table represent a snapshot in time. Evaluation results are published in either the 'Direct audio' category or the 'STT + text' category. The costs displayed on the leaderboard are in US dollars to execute the benchmark in its entirety. Average response time per question on the leaderboard is reported in seconds. DBS uses the formula provided in Section 5.2. Source: \href{https://benchmark.tazolabs.com/leaderboard}{DECIDE public leaderboard}.

\small\setlength{\tabcolsep}{4pt}
\begin{longtable}{p{.31\linewidth}p{.16\linewidth}r r r r}
\caption{Public DECIDE leaderboard snapshot, sorted by DBS.}\label{tab:full-leaderboard}\\
\toprule\textbf{Model}&\textbf{Input label}&\textbf{Accuracy}&\textbf{Cost (US\$)}&\textbf{Latency}&\textbf{DBS}\\\midrule\endfirsthead
\toprule\textbf{Model}&\textbf{Input label}&\textbf{Accuracy}&\textbf{Cost (US\$)}&\textbf{Latency}&\textbf{DBS}\\\midrule\endhead
Tazo Large&Direct audio&74.34\%&3.12&474 ms&71.70\\
Gemini Decision 1&Direct audio&71.56\%&1.21&892 ms&70.27\\
Qwen2.5 Omni 7B&Direct audio&64.76\%&2.68&518 ms&68.21\\
Qwen2.5 Omni 3B&Direct audio&61.87\%&2.65&508 ms&67.15\\
STT + Jev&STT + text&46.35\%&1.68&685 ms&59.96\\
Nirnaya Turbo 1.0&Direct audio&71.79\%&4.07&1,511 ms&59.17\\
SPEV&Direct audio&71.05\%&3.90&1,579 ms&58.67\\
Nirnaya Flash 1.0&Direct audio&65.65\%&3.96&1,473 ms&57.50\\
STT + Perplexity Decider Flash&STT + text&43.04\%&1.30&1,021 ms&56.07\\
STT + Liquid d1&STT + text&42.16\%&1.43&1,092 ms&54.79\\
STT + Tev1&STT + text&39.33\%&1.76&868 ms&54.39\\
Perceptron Mk1.5&Direct audio&65.48\%&1.75&2,939 ms&52.84\\
Gemini 2.5 Flash Lite&Direct audio&54.28\%&1.61&2,956 ms&49.21\\
Voxtral Small 24B&Direct audio&50.48\%&6.82&1,640 ms&47.67\\
STT + Qwen3.5-9B&STT + text&39.02\%&2.51&1,870 ms&46.45\\
GPT Audio&Direct audio&56.32\%&43.04&1,023 ms&40.14\\
MiMo V2.6 Pro&Direct audio&75.08\%&4.76&7,249 ms&39.48\\
Gemini 2.5 Flash&Direct audio&77.83\%&11.28&5,352 ms&39.34\\
GPT-Realtime-2.1 Mini&Direct audio&68.38\%&12.64&5,700 ms&36.02\\
Qwen3.8 Omni Flash&Direct audio&77.50\%&4.61&20,108 ms&28.14\\
GPT-Realtime-2.1&Direct audio&77.13\%&64.86&6,607 ms&27.14\\
STT + GPT-4o&STT + text&17.03\%&34.65&1,221 ms&25.18\\
Laya&Direct audio&10.79\%&6.26&2,328 ms&24.14\\
Gemini 2.5 Pro&Direct audio&77.79\%&59.97&12,309 ms&22.45\\
Meta Muse Spark&Direct audio&51.00\%&68.85&10,742 ms&19.37\\\bottomrule
\end{longtable}


\clearpage
\begin{thebibliography}{30}
\bibitem{superb} Yang et al. SUPERB: Speech processing Universal PERformance Benchmark. 2021. \url{https://arxiv.org/abs/2105.01051}
\bibitem{hear} Turian et al. HEAR: Holistic Evaluation of Audio Representations. 2022. \url{https://arxiv.org/abs/2203.03022}
\bibitem{mmau} Sakshi et al. MMAU: A Massive Multi-Task Audio Understanding and Reasoning Benchmark. 2024. \url{https://arxiv.org/abs/2410.19168}
\bibitem{voicebench} Chen et al. VoiceBench: Benchmarking LLM-Based Voice Assistants. 2024. \url{https://arxiv.org/abs/2410.17196}
\bibitem{slue} Shon et al. SLUE: New Benchmark Tasks for Spoken Language Understanding Evaluation on Natural Speech. 2022. \url{https://arxiv.org/abs/2111.10367}
\bibitem{dynamic} Huang et al. Dynamic-SUPERB: Towards A Dynamic, Collaborative, and Comprehensive Instruction-Tuning Benchmark for Speech. 2023. \url{https://arxiv.org/abs/2309.09510}
\bibitem{audiobench} Wang et al. AudioBench: A Universal Benchmark for Audio Large Language Models. 2024. \url{https://arxiv.org/abs/2406.16020}
\bibitem{airbench} Yang et al. AIR-Bench: Benchmarking Large Audio-Language Models via Generative Comprehension. 2024. \url{https://arxiv.org/abs/2402.07729}
\bibitem{qwen} Chu et al. Qwen-Audio: Advancing Universal Audio Understanding via Unified Large-Scale Audio-Language Models. 2023. \url{https://arxiv.org/abs/2311.07919}
\bibitem{moshi} Defossez et al. Moshi: a speech-text foundation model for real-time dialogue. 2024. \url{https://arxiv.org/abs/2410.00037}
\bibitem{jev} TypeSafe AI. Jev: a System One decision model. 2026. \url{https://typesafe.ai}
\bibitem{qwenjev} Chen et al. Qwen-Audio-Jev: A Unified Interface for Audio Decisions. 2026. \url{https://arxiv.org/abs/2610.21614}
\bibitem{d1} Liquid AI. Open D1: multimodal decision models with zero output tokens. 2026. \url{https://www.liquid.ai/blog/d1-open}
\bibitem{audiojev} mocomoco. AudioJev: a Jev-style audio decision model. 2026. \url{https://www.mocomoco.ai/en/news/audiojev-audio-decision-model}
\bibitem{taubench} Yao et al. tau-bench: A Benchmark for Tool-Agent-User Interaction in Real-World Domains. 2024. \url{https://arxiv.org/abs/2406.12045}
\bibitem{gslm} Kharitonov et al. On Generative Spoken Language Modeling from Raw Audio. 2021. \url{https://arxiv.org/abs/2102.01192}
\bibitem{audiolm} Borsos et al. AudioLM: a Language Modeling Approach to Audio Generation. 2022. \url{https://arxiv.org/abs/2209.03143}
\bibitem{mmsu} Wang et al. MMSU: benchmark for spoken-language understanding and reasoning. 2025. \url{https://arxiv.org/abs/2506.04779}
\bibitem{mmar} Ma et al. MMAR: a benchmark for reasoning across speech, environmental audio, and music. 2025. \url{https://arxiv.org/abs/2505.13032}
\bibitem{voxparadox} Pang et al. VoxParadox: benchmark for paralinguistic understanding in audio language models. 2026. \url{https://voxparadox.github.io/}
\bibitem{earsbench} PolyAI. EARS-bench. 2026. \url{https://huggingface.co/datasets/PolyAI/EARS-bench}
\bibitem{audiodecisionbench} Decagon. AudioDecisionBench and Decibel. 2026. \url{https://decagon.ai/blog/audiodecisionbench-and-decibel}
\bibitem{tazo} Tazo Labs. DECIDE public leaderboard. \url{https://benchmark.tazolabs.com/leaderboard}
\bibitem{hume} Hume AI. Audio Decisions API documentation. \url{https://dev.hume.ai/audio-decisions/docs/overview}
\bibitem{decagon} Decagon. Decibel: audio decision model. 2026. \url{https://decagon.ai/blog/audiodecisionbench-and-decibel}
\bibitem{polyai} PolyAI. Dialog-DCN-1-7B model card. \url{https://huggingface.co/PolyAI/Dialog-DCN-1-7B}
\end{thebibliography}
\end{document}